\pdfoutput=1
\documentclass[10pt,twocolumn,letterpaper]{article}
\usepackage[pagenumbers]{cvpr}
\usepackage{multirow}

\definecolor{cvprblue}{rgb}{0.21,0.49,0.74}
\usepackage[breaklinks,colorlinks,allcolors=cvprblue]{hyperref}
\hypersetup{pdftitle={HOI-World: Joint Video and 4D Geometry Generation for Hand-Object Interaction},pdfauthor={Shaocong Dong, Lihe Ding, Feiyu Yao, Chenxiao Yang, Li Yi, Dan Xu}}
\title{HOI-World: Joint Video and 4D Geometry\\ Generation for Hand-Object Interaction}
\author{Shaocong Dong\textsuperscript{1}\quad Lihe Ding\textsuperscript{2}\quad Feiyu Yao\textsuperscript{3,4}\quad Chenxiao Yang\textsuperscript{5}\quad Li Yi\textsuperscript{5}\quad Dan Xu\textsuperscript{1}}
\affiliation{\textsuperscript{1}\,The Hong Kong University of Science and Technology\qquad \textsuperscript{2}\,The Chinese University of Hong Kong\\
\textsuperscript{3}\,Shanghai Jiao Tong University\qquad \textsuperscript{4}\,Shanghai Qi Zhi Institute\qquad \textsuperscript{5}\,Tsinghua University}
\date{}
\makeatletter
\renewcommand{\@maketitle}{%
    \vspace*{2pt}%
    {\centering\huge\bfseries\@title\par}%
    \vspace{9pt}{\centering\large\@author\par}%
    \vspace{4pt}{\centering\@affiliation\par}%
    \vspace{4pt}{\centering\sffamily\urlstyle{same}\href{https://hoiworld4d.github.io/}{\nolinkurl{https://hoiworld4d.github.io/}}\par}%
}
\makeatother
\begin{document}

\twocolumn[{%
\renewcommand\twocolumn[1][]{#1}%
\maketitle
\begin{center}
    \centering
    \captionsetup{type=figure}
    \includegraphics[width=0.95\textwidth]{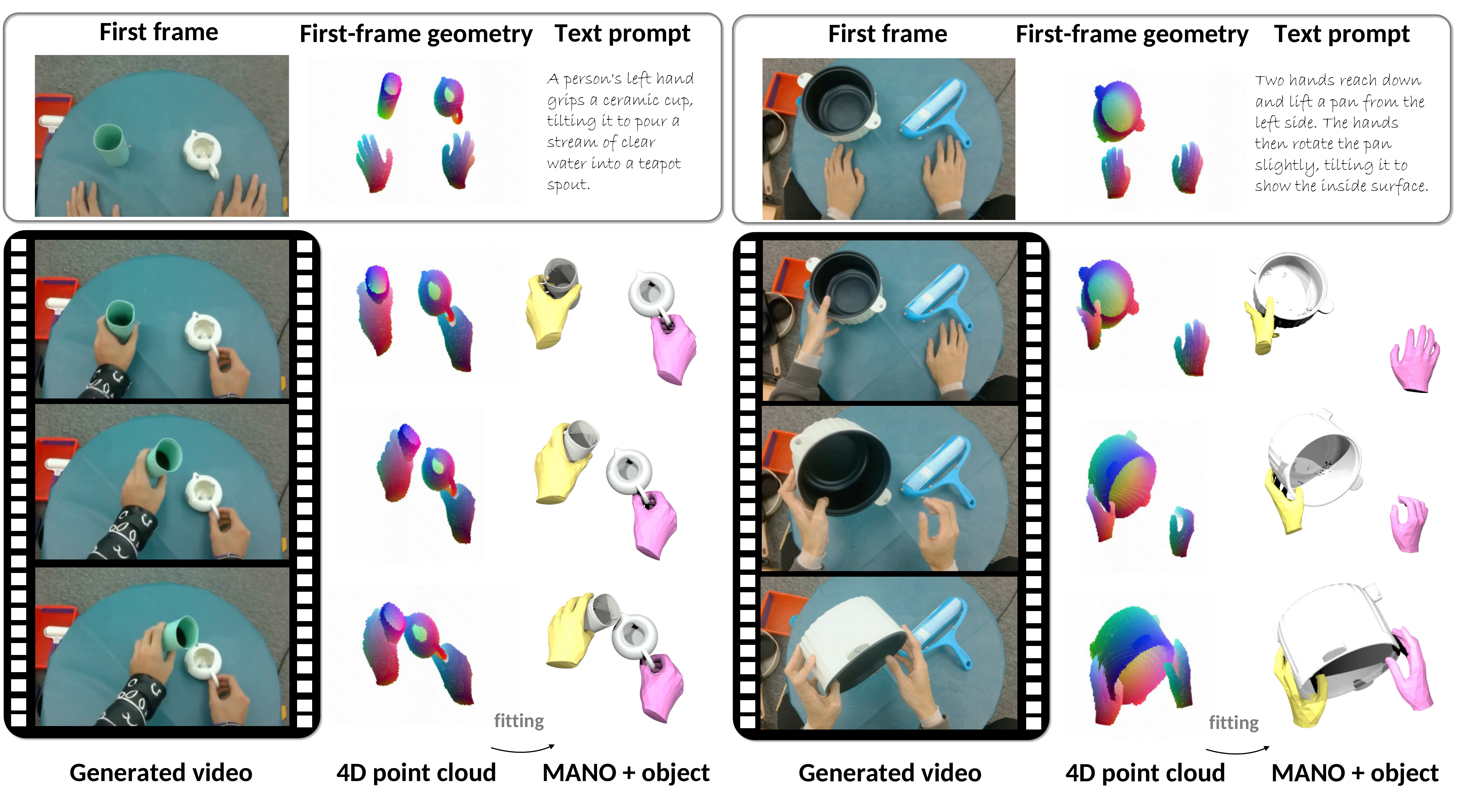}
    \captionof{figure}{%
    Given the first frame, its 3D hand-object geometry, and a text prompt (top), HOI-World generates a future video together with a 4D point cloud of the hands and objects in a single diffusion process (bottom). Points are colored by their canonical (first-frame) coordinates, so a color that stays on the same surface part across frames shows the temporal correspondence carried by the representation. MANO hands and rigid object poses are then recovered from the point clouds by fitting.
    }
    \label{fig:teaser}
\end{center}%
}]

\begin{abstract}
Forecasting hand-object interaction (HOI) in 4D is challenging because severe occlusion and limited HOI annotations make it difficult to learn broad interaction priors from task-specific datasets alone. Meanwhile, large-scale video generation models encode rich semantic and motion regularities, but these priors are not directly accessible for geometry-aware HOI reasoning due to a representation gap between 2D video latents and explicit 3D interaction states. We present HOI-World, which bridges this gap by extending a pretrained latent video diffusion model with a point-cloud latent branch and denoising video and geometry together in a unified latent space. We represent geometry as canonicalized 4D point clouds in which every point carries its current position, its position in the first frame, and a hand/object identity marker, enabling joint prediction of future RGB videos and aligned geometric states with built-in temporal correspondence. A lightweight post-processing stage further recovers structured interaction parameters, including rigid object motion and MANO hand parameters. Extensive experiments show that HOI-World improves contact consistency and reduces interpenetration over prior HOI motion generators. Starting from the same first frame, different prompts lead to different futures in both video and 3D.
\end{abstract}

\section{Introduction}
\label{sec:intro}

Hand-object interaction (HOI) is a fundamental process underlying dexterous manipulation, embodied perception, robot learning, and digital human understanding. In this paper we consider its forecasting: given an image of hands and objects, their 3D state, and a text instruction, predict what happens next, both as a video and in 3D (\cref{fig:teaser}). A useful computational model of HOI must go beyond appearance: it should capture how the hand and object evolve jointly in 3D over time, preserve interaction-consistent geometry, and maintain physically meaningful states that support reasoning about motion, contact, and control.

Despite rapid progress in 4D HOI modeling, current approaches still face a central limitation: they often lack access to broad, scalable priors on how interactions unfold in the real world. Existing methods~\cite{christen2024diffh2o, he2025syncdiff} can impose geometric structure or learn interaction patterns from curated HOI datasets, but such supervision is necessarily limited in scale and diversity. Modern video diffusion models, trained on internet-scale corpora, have already internalized rich knowledge about motion dynamics, object behavior, hand movement regularities, and temporal scene evolution. Yet this prior has not been fully translated into 4D HOI modeling, because these models operate in a 2D video latent space, whereas physically meaningful interaction modeling requires explicit geometric states in 3D and 4D; even when a video generator is coupled with hand-object motion, the 3D sequence still comes from a separate model~\cite{dang2025svimo}. The knowledge exists, but it is not directly accessible in a form suitable for interaction-centric geometric reasoning.

We address this gap with HOI-World, which integrates explicit 4D geometry generation into a pretrained latent video diffusion framework. Our central idea is to treat 4D geometry generation not as an auxiliary prediction task, but as part of the same latent generative process that produces future video. Concretely, we augment the latent representation of a pretrained video diffusion model with compact multi-frame geometry latents encoded by a pretrained point-cloud VAE, and perform diffusion over the concatenated video-and-geometry latent representation. The model thus builds on the generalization ability of the video foundation model instead of learning interaction dynamics from HOI data alone.
Given the current state of a scene and an instruction, the model rolls out both what will be seen and how the 3D state evolves.

What geometry should such a model generate? Rather than directly modeling the full HOI state in a highly parameterized form, which can be complex and restrictive, we use canonicalized 4D point clouds, in which every point carries its current position, its position in the first frame, and a marker of the hand or object it belongs to. Point clouds retain explicit 3D spatial structure and temporal evolution, while avoiding the modeling overhead and strong assumptions associated with fully parameterized hand-object dynamics; in our ablation, generating MANO and object pose parameters directly is the weakest variant. The first-frame coordinates serve as temporal correspondence cues, which enable a lightweight post-processing stage to recover parameterized interaction states, including rigid object motion and MANO hand parameters.

In summary, our contributions are threefold:

\begin{itemize}

 \item We propose a canonicalized 4D point-cloud representation of hand-object interaction in which every point carries its current position, its first-frame position, and an instance marker, compressed by a latent-set VAE whose occupancy-field decoder is queried coarse-to-fine. It is dense enough to be denoised by a video backbone and structured enough to be converted back to parametric states.

 \item We propose a latent-space integration strategy that concatenates these geometry latents with the video latents of a pretrained video diffusion transformer and denoises them jointly, conditioned on text, the first frame, and the first-frame geometry, so that one model generates an RGB video and a temporally aligned canonicalized 4D point-cloud sequence.

 \item We propose a recovery procedure, based on canonical proxy anchors, that turns the generated grid-sampled points into rigid object poses and MANO hand parameters, connecting generative video modeling with structured HOI representations.

\end{itemize}

Extensive experiments show that HOI-World produces more contact-consistent and physically plausible hand-object dynamics than prior HOI generators, follows text prompts more faithfully, and generalizes beyond its training data.

\section{Related Work}
\label{sec:related}
\noindent\textbf{Video generation and geometry-aware video models.}
Large-scale video generation has advanced rapidly in recent years, with latent video models and transformer-based backbones substantially improving semantic alignment, temporal coherence, and controllability. Representative systems such as~\cite{chen2024videocrafter2, ma2024latte, yang2024cogvideox, wan2025wan, kong2024hunyuanvideo} show that pretrained video foundation models can serve as strong generic priors for downstream spatiotemporal generation tasks. A growing line of work makes such models geometry-aware by generating depth, point maps, or scene flow together with RGB~\cite{zhang2025wvd, chen2025fdnex, zhen2025tesseract, aether2025, fang2025worldreel, feng2026gensight}. One4D~\cite{mi2026one4d} uses separate LoRA adapters to jointly generate RGB frames and pixel-aligned point maps. HOI-World generates complete hand and object point clouds. Each point retains its instance identity and correspondence to the first frame, allowing us to recover object poses and MANO parameters.

\noindent\textbf{HOI reconstruction.}
A large body of work studies recovering hands, manipulated objects, and their interactions from images or videos. Earlier benchmarks and reconstruction pipelines include~\cite{hampali2021ho, hampali2020honnotate, chao2021dexycb, liu2022hoi4d, fan2023arctic, banerjee2025hot3d}, which have progressively expanded the scale, realism, and annotation richness of hand-object data. On the method side, prior work has explored hand-object pose estimation, object reconstruction, and joint interaction modeling under severe occlusion and contact, including~\cite{fan2024hold, jiang2025handheld, chen2025hort, wang2025magichoi, chen2026forehoi, shi2026agile}. These methods recover geometry from an observed video; applying them to a generated video would add a second stage that is sensitive to occlusion, whereas we generate the geometry together with the video.

\noindent\textbf{HOI generation.}
One line of work synthesizes 3D hand-object or human-object motion from text, action labels, or an egocentric image~\cite{shimada2023macs, christen2024diffh2o, cha2024text2hoi, peng2025hoidiff, he2025syncdiff, huang2025hoigpt, li2025latenthoi, tian2025funhoi, zhou2025megohand, zeng2026flowhoi, li2025vitra}. These methods show that explicitly modeling contact, interaction layout, or affordance structure can improve the realism and controllability of HOI synthesis, but they are trained on motion-capture data, operate in specialized HOI representations, and produce no video. A second line edits or generates HOI videos~\cite{fan2025rehold, xue2024hoiswap}, including world models that roll out egocentric video from given hand actions~\cite{li2026egohoi}; these primarily target visual plausibility and output no explicit geometry. Closest to our work are methods that generate video together with motion. SViMo~\cite{dang2025svimo} synchronizes video and motion diffusion and obtains explicit 3D interaction sequences with a separate 3D diffusion model; others co-generate video with hand actions or with point tracks of visible surfaces~\cite{sun2026handworld, wu2026p3wam, dang2026harmohoi}. In contrast, HOI-World takes the first-frame 3D geometry as input and generates full hand and object point clouds with built-in correspondence inside the video model itself, from which MANO parameters and rigid object poses are recovered.

\begin{figure*}[t]
\centering{\includegraphics[width=\linewidth]{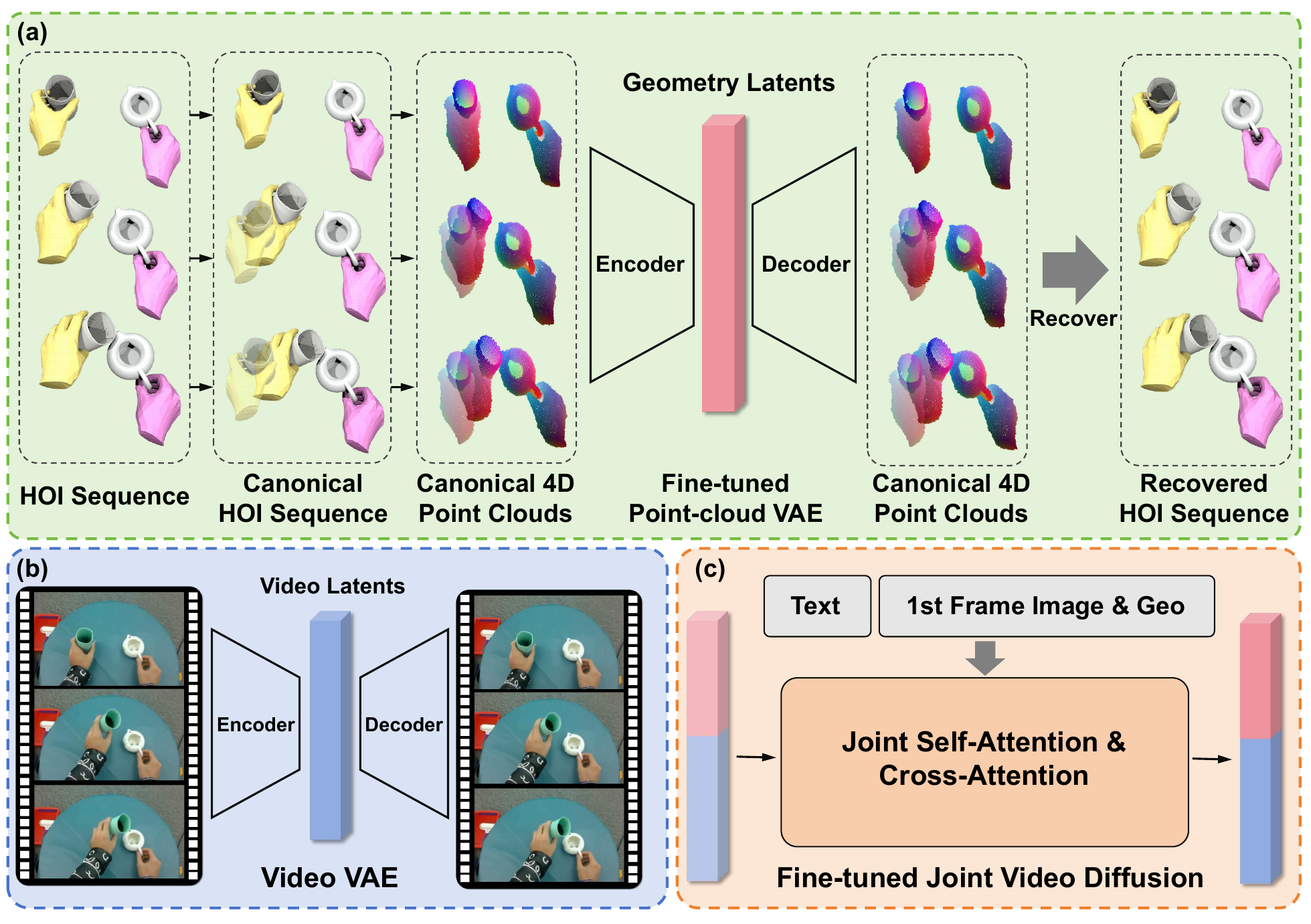}}
\caption{Overview of HOI-World. (a) A point-cloud VAE, fine-tuned from a 3DShape2VecSet-style model, encodes each frame of the canonicalized 4D HOI point cloud into compact geometry latents and decodes them back at inference; hands and objects are recovered from the decoded point clouds. (b) The pretrained video VAE encodes RGB frames into video latents. (c) The geometry latents are concatenated with the video latents, and a fine-tuned video diffusion transformer denoises both jointly, conditioned on the text prompt, the first frame, and the first-frame geometry.
}
\label{fig:overview}
\end{figure*}

\section{Method}
\label{sec:method}

HOI-World jointly predicts future RGB observations and canonicalized 4D geometric states; Fig.~\ref{fig:overview} summarizes the overall pipeline. We begin by defining the task and the representation used throughout the paper (\S\ref{subsec:problem}). We then learn a compact latent representation for canonicalized 4D HOI point clouds (\S\ref{subsec:pcvae}), concatenate these geometry latents with video latents in a unified latent space and train a joint conditional generator (\S\ref{subsec:joint}), and finally recover parameterized HOI states from the generated point clouds via lightweight post-processing (\S\ref{subsec:recover}).

\subsection{Problem Definition}
\label{subsec:problem}

Given a text prompt $y$, an initial RGB frame $I_0$, and an initial canonicalized point-cloud frame $P_0$, our goal is to generate a future RGB video $\mathbf{I}=\{I_t\}_{t=0}^{T-1}$ together with a temporally aligned sequence of geometric states $\mathbf{P}=\{P_t\}_{t=0}^{T-1}$.
Rather than directly generating a fully parameterized HOI state inside the generative model, we use canonicalized 4D point clouds as an intermediate geometric representation.

Each point-cloud frame $P_t \in \mathbb{R}^{N\times 9}$ contains $N$ points sampled from the hand and object surfaces ($N{=}8{,}192$ in our experiments), and each point is represented as
\begin{equation}
\begin{aligned}
p_t^{(i)}=\big[&x_t^{(i)},y_t^{(i)},z_t^{(i)},\;c_x^{(i)},c_y^{(i)},c_z^{(i)},\\
&m_{r,t}^{(i)},m_{g,t}^{(i)},m_{b,t}^{(i)}\big].
\end{aligned}
\end{equation}
The first three channels are the point coordinates at time $t$. The second three channels are canonical coordinates inherited from the corresponding point in the initial frame:
\begin{equation}
[c_x^{(i)},c_y^{(i)},c_z^{(i)}]=[x_0^{(i)},y_0^{(i)},z_0^{(i)}], \quad \forall t.
\end{equation}
The last three channels $\mathbf{m}_t^{(i)}=[m_{r,t}^{(i)},m_{g,t}^{(i)},m_{b,t}^{(i)}]$ form an instance-aware colored marker that identifies which hand or object a point belongs to. Specifically, we assign fixed marker colors to the left and right hands, while each manipulated object is assigned a color from a predefined palette. During training, we add small perturbations to these marker codes to improve the robustness of VAE reconstruction and decoding. This makes the representation more informative than a standard dynamic point cloud: besides geometry, it also provides lightweight temporal correspondence and instance-disambiguation cues that later support motion decomposition into object transforms and hand parameters.

The representation can also be read as a simplified scene flow to the first frame: subtracting the canonical coordinates from the current ones gives each point's displacement, so every occupied spatial location in a frame can be traced back to a reference location in the initial frame.

\noindent\textbf{First-frame geometry.}
On the datasets, $P_0$ is sampled from the annotated hand and object meshes of the first frame. For an in-the-wild image, we estimate it from the image alone: hand poses come from HaMeR~\cite{pavlakos2024hamer}, camera intrinsics and depth from MoGe-2~\cite{wang2025moge2}, and a template of each object is modeled by a multimodal language model (\texttt{gpt-6-astra}) and placed by aligning its rendering with the image and the estimated depth.

\noindent\textbf{Preliminaries.}
Our joint generator is built on top of a pretrained latent video diffusion model~\cite{wan2025wan}. A video VAE with encoder $\mathcal{E}_{\mathrm{img}}$ and decoder $\mathcal{D}_{\mathrm{img}}$ compresses a video $\mathbf{I}$ into a latent tensor $z^{\mathrm{img}}=\mathcal{E}_{\mathrm{img}}(\mathbf{I})$, and a Diffusion Transformer (DiT)~\cite{peebles2023dit} is trained on these latents with flow matching: for a data latent $z$, a Gaussian sample $\epsilon\sim\mathcal{N}(0,I)$, and a noise level $\tau\in[0,1]$, the network receives the interpolation $z^{(\tau)}=(1-\tau)z+\tau\epsilon$ and predicts the velocity $\epsilon-z$. We keep this formulation and extend the latent space and the conditioning pathway so that the same DiT jointly models RGB video latents and geometry latents.

\subsection{Point-Cloud Latent Representation}
\label{subsec:pcvae}

To integrate geometry into the video backbone, we first construct a compact latent space for canonicalized 4D HOI point clouds. We employ a point-cloud VAE inspired by latent 3D generative models such as 3DShape2VecSet-style architectures~\cite{zhang20233dshape2vecset, zhang2024clay}, but adapted to dynamic HOI scenes with larger spatial extent and substantial empty space.

The encoder $\mathcal{E}_{\mathrm{pc}}$ takes a sampled point cloud $P_t \in \mathbb{R}^{N\times 9}$ from frame $t$ as input and maps it to a set of latent tokens
\begin{equation}
z_t^{\mathrm{pc}}=\mathcal{E}_{\mathrm{pc}}(P_t), \qquad z_t^{\mathrm{pc}}\in\mathbb{R}^{M\times d},
\label{eq:pc-latent}
\end{equation}
where $M$ is the number of latent tokens and $d$ is the token dimension ($M{=}1024$ and $d{=}64$ in our experiments).

Following the standard latent-set VAE design~\cite{zhang20233dshape2vecset, zhang2024clay}, the decoder does not reconstruct the input points in a point-wise manner. Instead, it first transforms the latent set into decoded field tokens,
\begin{equation}
s_t=\mathcal{D}_{\mathrm{pc}}(z_t^{\mathrm{pc}}), \qquad s_t\in\mathbb{R}^{M'\times d},
\label{eq:pc-field-tokens}
\end{equation}
which parameterize an implicit occupancy field conditioned on the latent geometry. We then query this field at arbitrary 3D locations $x\in\mathbb{R}^3$ via cross-attention between the query embedding and the decoded field tokens:
\begin{equation}
\begin{aligned}
\hat{y}_t(x)&=\mathcal{Q}_{\mathrm{pc}}(s_t, x)\\
&=\big[ \hat{o}_t(x),\; \hat{c}_{x,t}(x),\; \hat{c}_{y,t}(x),\; \hat{c}_{z,t}(x),\\
&\qquad \hat{m}_{r,t}(x),\; \hat{m}_{g,t}(x),\; \hat{m}_{b,t}(x) \big].
\end{aligned}
\label{eq:pc-query}
\end{equation}
Here, $\hat{o}_t(x)\in[0,1]$ is the occupancy value at query location $x$, while the remaining six channels represent the predicted canonical coordinates and the decoded instance-aware marker code, respectively.

Although the encoder input is a sampled point cloud, the decoder is thus queried on spatial grids rather than directly outputting a point set. In practice, we evaluate Eq.~\eqref{eq:pc-query} on grid points and recover the point-cloud geometry implicitly by selecting grid locations whose occupancy exceeds a threshold; the associated canonical coordinates and instance-marker codes are taken from the same queried outputs.

A dense high-resolution grid is inefficient in HOI scenes because the global interaction volume is often much larger than the hand or manipulated object, leaving most spatial locations empty. We therefore adopt a hierarchical grid design. We first query the decoded field on a coarse $64^3$ grid $\mathcal{G}_{\mathrm{coarse}}$ covering the full scene range and use the predicted occupancy to identify the active cells $\mathcal{A}_t$. We then refine only those cells with a denser set of query points $\mathcal{G}_{\mathrm{fine}}(\mathcal{A}_t)$, $4^3$ per cell. This coarse-to-fine querying strategy greatly improves efficiency while preserving local geometric detail around the hand-object interaction.

\subsection{Joint Conditional Generation in the Unified Latent Space}
\label{subsec:joint}

Given a training sample $(\mathbf{I},\mathbf{P})$, we encode the video into appearance latents $z^{\mathrm{img}}$ and the point-cloud frames into geometry latents $z_t^{\mathrm{pc}}$ (Eq.~\ref{eq:pc-latent}). To align the geometry branch with the temporal compression of the pretrained video VAE, we encode only every fourth point-cloud frame when forming geometry latents, since the video VAE compresses each 4-frame RGB chunk into one latent step~\cite{wan2025wan}. Concretely, the geometry branch uses the temporally downsampled sequence $\{P_{k}\}$, and we stack the resulting latents $\{z_{k}^{\mathrm{pc}}\}$ to form $z^{\mathrm{pc}}$. Lightweight projection layers map $z^{\mathrm{pc}}$ into the video latent space, and we concatenate the result with $z^{\mathrm{img}}$ along the token dimension to obtain the unified latent $z$, which the DiT backbone denoises as a single sequence for aligned video-geometry generation. The video VAE, the point-cloud VAE, and the text encoder are kept frozen; the DiT and the projection layers are fine-tuned.

The joint model is conditioned on three signals: a text prompt $y$, the first RGB frame $I_0$, and the first point-cloud frame $P_0$. The text prompt provides high-level semantic guidance, while the two first-frame conditions anchor the generated sequence in both appearance and geometry. In particular, the first-frame point cloud is first encoded as a geometry latent $z_0^{\mathrm{pc}}=\mathcal{E}_{\mathrm{pc}}(P_0)$, which is injected as a clean conditioning token without additional noise. Its timestep embedding is set to the boundary condition corresponding to $\tau=0$, so that it serves as a fixed geometric anchor throughout denoising. Under the flow matching framework, we sample $\epsilon \sim \mathcal{N}(0,I)$, form $z^{(\tau)}=(1-\tau)z+\tau\epsilon$ over the \emph{joint} latent, and train the DiT backbone with
\begin{equation}
\mathcal{L}_{\mathrm{joint}}
=
\mathbb{E}_{z,\epsilon,\tau}
\left[
\left\|
\mathrm{DiT}_\theta\big(z^{(\tau)},\tau,y,I_0,z_0^{\mathrm{pc}}\big) - (\epsilon-z)
\right\|_2^2
\right].
\end{equation}

After generation, the final latent is split back into appearance and geometry branches. The video branch is decoded by the pretrained video decoder $\mathcal{D}_{\mathrm{img}}$, while the geometry branch is decoded frame by frame by the point-cloud field decoder.

\subsection{Recovering Parameterized Hand-Object Motion}
\label{subsec:recover}

The generated canonicalized 4D point clouds provide a geometry-aware proxy of the evolving HOI state. Many downstream applications require a more structured parameterization, \eg, rigid object poses and MANO hand parameters~\cite{romero2022mano}. We recover these through lightweight post-processing.
\paragraph{Object branch.}
We exploit the canonical coordinates as temporal correspondences: each decoded object point provides a (canonical, current) position pair that directly constrains a rigid transform. We first estimate the transform via correspondence-based alignment, then refine it with ICP~\cite{besl1992icp} registration to absorb residual correspondence noise.
\paragraph{Hand branch.}
Directly matching decoded grid points to a parametric hand model is unreliable, because the decoded points lie on a volumetric grid rather than on the MANO surface. We address this with a \emph{canonical proxy anchor} mechanism that bridges grid-sampled geometry and the parametric surface through a three-step procedure:
\begin{enumerate}
\item \textbf{Anchor binding.} Each decoded hand point carries a canonical coordinate that localizes it on the initial-frame geometry. We project these canonical coordinates onto the canonical MANO mesh surface via nearest-face lookup, obtaining for each point a fixed surface binding: a triangle index and barycentric coordinates.

\item \textbf{Differentiable surface query.} For each anchor, Step 1 has already fixed a triangle ID $(v_a,v_b,v_c)$ and barycentric weights $(\lambda_a,\lambda_b,\lambda_c)$. During optimization, MANO predicts a posed mesh; we then read the three posed vertices of that triangle and compute the anchor point by the same weighted sum
\begin{equation}
\mathbf{s}=\lambda_a\mathbf{v}_a+\lambda_b\mathbf{v}_b+\lambda_c\mathbf{v}_c.
\end{equation}
The triangle ID and weights are constants, so only vertex positions change with MANO parameters, making this query fully differentiable.

\item \textbf{Fitting.} We optimize global orientation, articulation pose, and translation by minimizing the distance between the queried posed surface points and the decoded current-frame positions, together with a light pose regularization prior. This typically converges within a few hundred gradient steps.
\end{enumerate}
Appendix~\ref{sec:supp_recover} gives the detailed formulation and analysis.

\begin{figure*}[t]
\centering{\includegraphics[width=\linewidth]{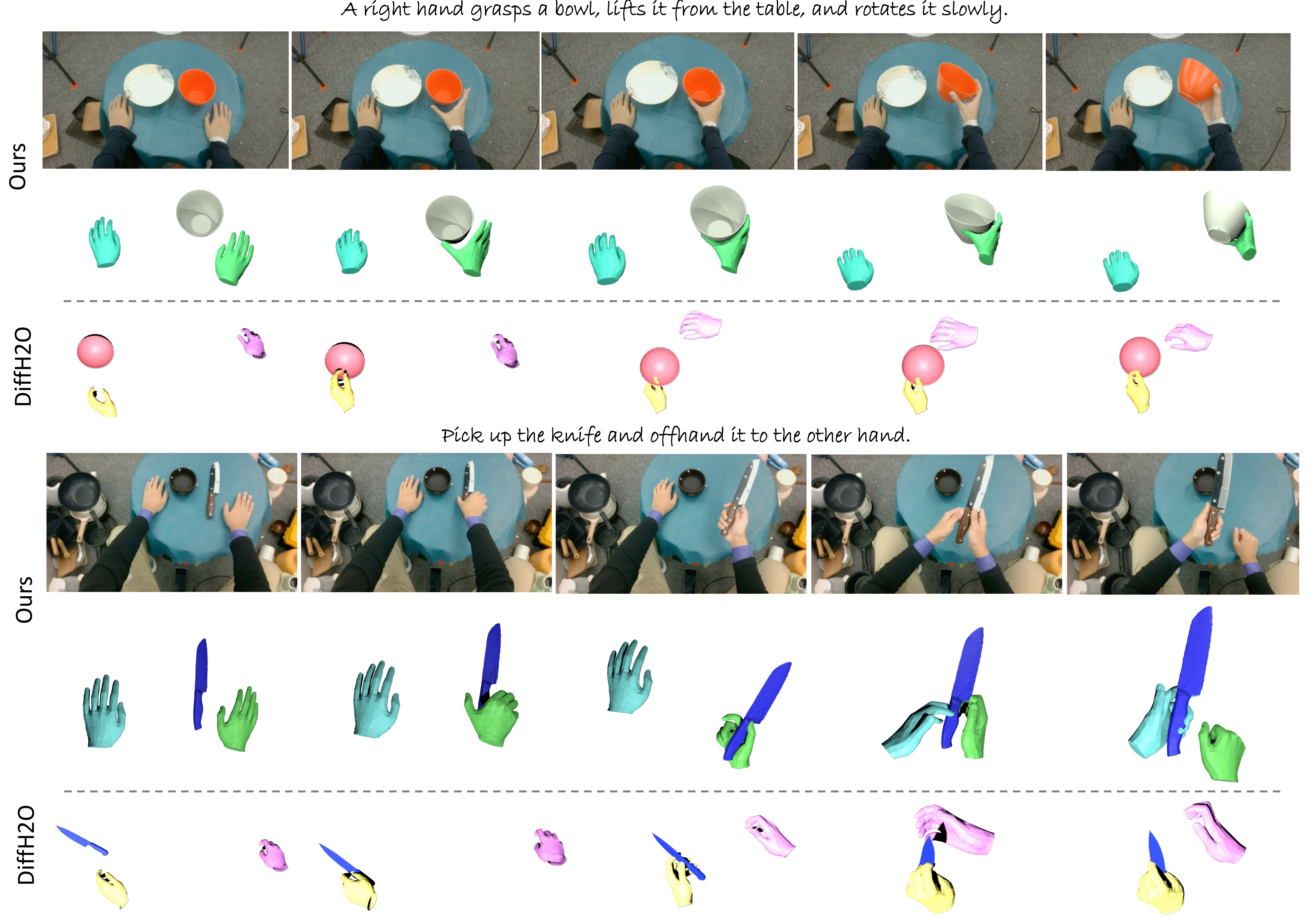}}
\caption{Comparison with DiffH2O~\cite{christen2024diffh2o}. For each prompt, we show our generated video and the recovered hands and objects (``Ours''), and the motion generated by DiffH2O below the dashed line. Our results follow the prompt more closely and keep the interaction geometry more stable over time.
}
\label{fig:comp}
\end{figure*}

\section{Experiments}
\label{sec:exp}

\subsection{Datasets and Implementation}

\noindent\textbf{Datasets.}
We train and evaluate HOI-World on two hand-object interaction datasets: HOT3D~\cite{banerjee2025hot3d} and TACO~\cite{liu2024taco}. HOT3D provides diverse egocentric HOI videos with challenging occlusions and fast object manipulations, while TACO contains dense hand-object interaction sequences suitable for both visual and geometric evaluation. We use the official training and testing splits of these datasets, and use Qwen2-VL~\cite{wang2024qwen2} to annotate text captions for video clips as textual conditions. TACO has four test splits: Test1 contains tool-action-object triplets and object geometries seen in training, while Test2, Test3, and Test4 hold out object geometries, triplets, and object categories, respectively.

\noindent\textbf{Implementation.}
Our geometry branch is built by extending and fine-tuning a pretrained CraftsMan3D~\cite{li2024craftsman3d} VAE for 4D canonicalized HOI representation learning; it is frozen afterwards. We then extend and fine-tune a pretrained Wan 2.2-5B~\cite{wan2025wan} as the joint video-geometry generator. Each sample has $T{=}41$ frames. VAE training is conducted on 16 NVIDIA \textsc{A100} GPUs for 2 days, and DiT training is conducted on 32 NVIDIA \textsc{A100} GPUs for 14 days.

\subsection{Qualitative Results}
\begin{figure*}[t]
\centering{\includegraphics[width=\linewidth]{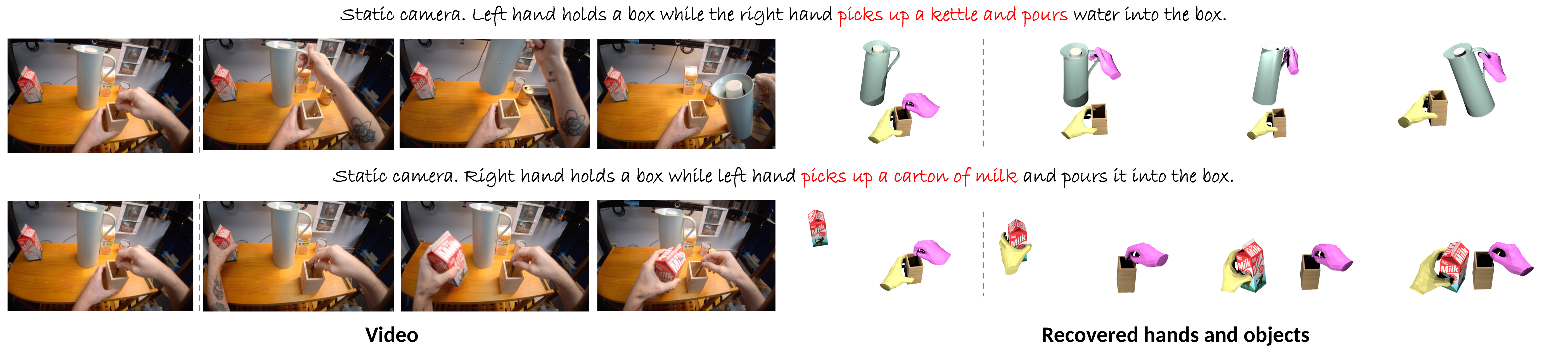}}
\caption{Different futures from the same first frame. The two rows start from the same first-frame condition (left of each dashed line) and differ only in the text prompt (key phrase in red): the model picks up the kettle in one and the milk carton in the other, in both the generated video and the recovered hands and objects.
}
\label{fig:futures}
\end{figure*}

\begin{figure*}[t]
\centering{\includegraphics[width=\linewidth]{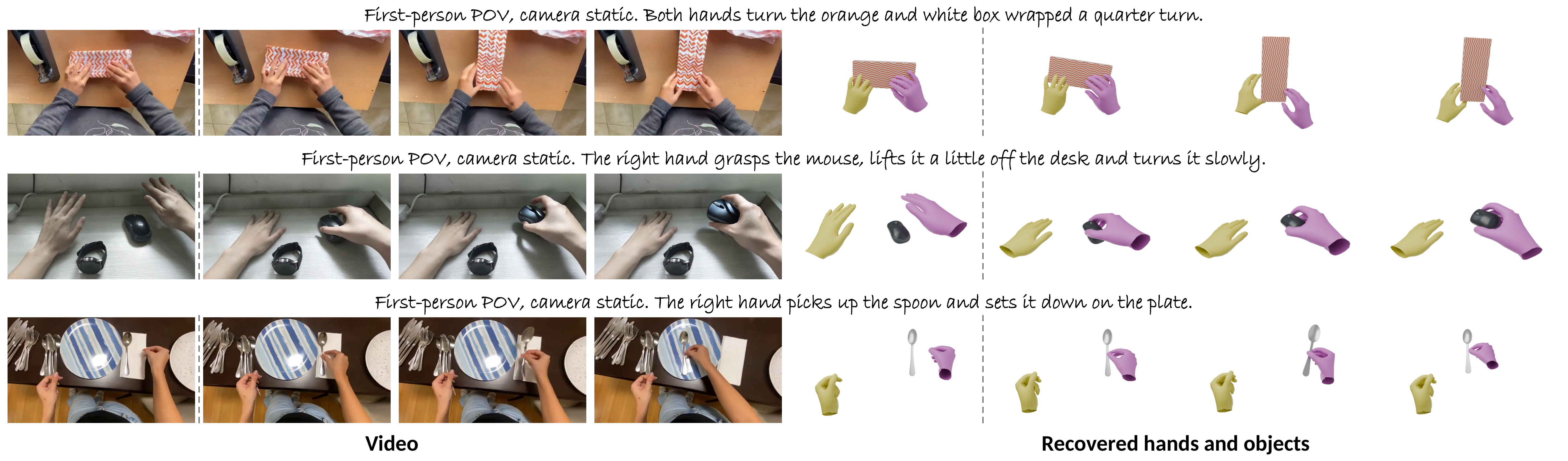}}
\caption{In-the-wild results. Each row is one example: the prompt, the first frame and three generated frames (left), and the hands and objects recovered from the generated 4D point clouds, rendered from the same viewpoint (right). The first-frame geometry, left of each dashed line, is estimated from the image.
}
\label{fig:wild}
\end{figure*}

\cref{fig:teaser,fig:comp,fig:futures,fig:wild} present qualitative results. HOI-World produces interaction-consistent future trajectories in which the video and the hand-object geometry agree.

Compared with DiffH2O~\cite{christen2024diffh2o}, our method more closely follows the prompt instructions and yields a more temporally stable interaction geometry across frames (\cref{fig:comp}). Starting from the same first frame, different prompts lead to different futures in both the video and the recovered geometry (\cref{fig:futures}). HOI-World also generalizes to in-the-wild images (\cref{fig:wild}); their first-frame geometry is estimated from the image alone (\S\ref{subsec:problem}), so the first-frame condition is easy to obtain in practice. Appendix~\ref{sec:more} shows more examples and a qualitative ablation.

\begin{table*}[t]
    \centering
    \footnotesize
    \begin{minipage}[t]{0.6\textwidth}
    \centering
    \setlength{\tabcolsep}{3.4pt}
    \caption{Contact-state IoU (CSIoU) and interpenetration volume (IV) on the four TACO test splits (Test1: seen; Test2--4: unseen object geometries, triplets, and categories). Numbers of prior methods are taken from~\cite{he2025syncdiff}; the bottom block ablates HOI-World. The best generative result per column is in bold.}
    \label{tab:main_quant_taco}
    \renewcommand{\arraystretch}{1.179}%
    \begin{tabular}{@{}lcccccccc@{}}
        \toprule
        & \multicolumn{4}{c}{CSIoU (\%) $\uparrow$}
        & \multicolumn{4}{c}{IV (cm$^3$) $\downarrow$} \\
        \cmidrule(lr){2-5}\cmidrule(l){6-9}
        Method & Test1 & Test2 & Test3 & Test4
        & Test1 & Test2 & Test3 & Test4 \\
        \midrule
        \textcolor{gray}{Ground truth}
        & \textcolor{gray}{100.00} & \textcolor{gray}{100.00} & \textcolor{gray}{100.00} & \textcolor{gray}{100.00}
        & \textcolor{gray}{4.56} & \textcolor{gray}{3.60} & \textcolor{gray}{4.24} & \textcolor{gray}{3.50} \\
        \midrule
        MACS~\cite{shimada2023macs}
        & 56.81 & 53.79 & 21.38 & 12.09
        & 13.18 & 18.57 & 10.33 & 8.99 \\
        DiffH2O~\cite{christen2024diffh2o}
        & 62.29 & 46.38 & 42.12 & 16.38
        & 10.25 & 15.21 & 4.67 & 5.70 \\
        SyncDiff~\cite{he2025syncdiff}
        & 73.00 & \textbf{70.94} & 43.22 & \textbf{26.70}
        & 6.64 & 3.81 & \textbf{4.02} & 7.73 \\
        HOI-World (ours)
        & \textbf{75.10} & 67.85 & \textbf{49.30} & 24.15
        & \textbf{4.92} & \textbf{3.73} & 4.56 & \textbf{4.88} \\
        \midrule
        \multicolumn{9}{@{}l}{\emph{Ablations of HOI-World}} \\
        w/o video branch
        & 62.40 & 56.25 & 39.10 & 24.85
        & 8.36 & 6.05 & 5.74 & 8.11 \\
        w/o point clouds
        & 59.15 & 43.02 & 30.48 & 15.92
        & 12.92 & 10.66 & 6.21 & 7.84 \\
        w/o canonical coords
        & 71.82 & 66.44 & 42.36 & 22.31
        & 7.18 & 4.92 & 4.73 & 7.42 \\
        \bottomrule
    \end{tabular}
    \end{minipage}\hfill
    \begin{minipage}[t]{0.37\textwidth}
    \centering
    \setlength{\tabcolsep}{4.2pt}
    \caption{Pass rates (\%, $\uparrow$) in the semantic-and-physical study. NP: no obvious interpenetration; KP: kinematic plausibility; SC: semantic consistency; VGC: video-geometry consistency.}
    \label{tab:user_study}
    \renewcommand{\arraystretch}{1.0}%
    \begin{tabular}{@{}lcccc@{}}
        \toprule
        Method & NP & KP & SC & VGC \\
        \midrule
        \multicolumn{5}{@{}l}{\emph{VLM judge}} \\
        \textcolor{gray}{Ground truth} & \textcolor{gray}{97.0} & \textcolor{gray}{94.0} & \textcolor{gray}{92.0} & \textcolor{gray}{95.0} \\
        DiffH2O & 58.0 & 52.0 & 51.0 & -- \\
        HOI-World (ours) & \textbf{79.0} & \textbf{76.0} & \textbf{74.0} & \textbf{75.0} \\
        w/o video branch & 71.0 & 68.0 & 61.0 & 69.0 \\
        w/o point clouds & 52.0 & 49.0 & 57.0 & 51.0 \\
        w/o canonical coords & 74.0 & 71.0 & 69.0 & 71.0 \\
        \midrule
        \multicolumn{5}{@{}l}{\emph{Human raters}} \\
        DiffH2O & 55.7 & 52.1 & 45.7 & -- \\
        HOI-World (ours) & \textbf{77.1} & \textbf{74.3} & \textbf{69.3} & \textbf{76.4} \\
        w/o video branch & 63.6 & 66.4 & 58.6 & -- \\
        w/o point clouds & 50.7 & 48.6 & 45.7 & 49.3 \\
        w/o canonical coords & 62.9 & 60.0 & 64.3 & 67.9 \\
        \bottomrule
    \end{tabular}
    \end{minipage}
\end{table*}

\subsection{Quantitative Results}

Following the setting in~\cite{he2025syncdiff}, we conduct quantitative evaluation on TACO's official test splits and focus on two geometry-centric metrics: CSIoU and IV. Specifically, CSIoU measures the temporal overlap between generated and ground-truth contact states (higher is better), while IV (Interpenetration Volume) quantifies the severity of hand-object penetration (lower is better). We compare against representative HOI generation baselines~\cite{shimada2023macs, christen2024diffh2o, he2025syncdiff}, whose numbers we take from~\cite{he2025syncdiff}. These baselines are conditioned on action and object labels and on the object geometry, whereas HOI-World additionally observes the first RGB frame and the first-frame geometry. The comparison is therefore not like-for-like; it reflects our setting of predicting the future from an observed current state.

\cref{tab:main_quant_taco} reports the comparison on TACO hand-object sequences. HOI-World obtains the best result in five of the eight columns and SyncDiff in the other three, and its interpenetration volume stays within 1.4\,cm$^3$ of the ground truth on all four splits. This suggests that explicitly modeling 4D HOI geometry in the unified latent space leads to more contact-faithful and physically reasonable interaction generation. The lower block of \cref{tab:main_quant_taco} reports the three controlled ablations used throughout \cref{sec:exp}. While these metrics capture geometry-level interaction quality, they do not fully reflect whether the generated motions are semantically correct and visually consistent with the rendered outputs. We therefore complement them with a semantic-and-physical pass-rate study.

\noindent\textbf{Semantic-and-physical pass-rate study.} We render each generated 4D HOI sequence into a video and evaluate it with four binary criteria: (1) whether there is obvious hand-object interpenetration, (2) whether the motion is kinematically reasonable, (3) whether the motion matches the semantic condition specified by the input prompt and first frame, and (4) whether the rendered video and the generated geometry are mutually consistent. The last criterion is only applicable to HOI-World, since our method explicitly generates both modalities. We construct a carefully curated test set covering diverse interaction types and evaluate each case using both a VLM-based judge and human raters. The VLM judge evaluates 100 cases, while the human study involves 14 participants from diverse backgrounds, each rating 10 randomly assigned cases. For every criterion, the evaluator only answers success or failure, and we report the average pass rate in \cref{tab:user_study}. Appendix~\ref{sec:study} describes the evaluation protocol and gives an example prompt. Among all methods and variants, HOI-World achieves the highest pass rate on every criterion under both evaluators, supporting that our joint generation framework produces more reliable HOI dynamics.

\subsection{Ablation Studies}
We perform three controlled ablations on TACO under the same data, training steps (about 80K), and conditioning setup, to isolate the contribution of the three key components in HOI-World: the video branch, the explicit 4D geometric intermediate, and the canonicalized representation. The full model is the best in every column of \cref{tab:user_study} and in seven of the eight columns of \cref{tab:main_quant_taco}; the exception is CSIoU on Test4, where the variant without the video branch is 0.7 points higher.

\medskip\noindent\textbf{w/o video branch.}
In this variant, we remove the RGB video branch and train the model to generate only the 4D geometry branch. Performance drops in all other columns, indicating that the pretrained video diffusion branch provides useful semantic and motion priors beyond visual synthesis itself. This trend is also reflected in the semantic-and-physical pass-rate study: compared with HOI-World, all pass rates decrease under the VLM evaluator and human evaluation. Under the VLM judge the largest drop is in semantic consistency (74.0 to 61.0), which human raters also penalize (69.3 to 58.6), showing that the video branch plays a key role in preserving recognizable and condition-aligned interaction dynamics.

\medskip\noindent\textbf{w/o point clouds.}
Here, we replace our intermediate 4D canonicalized point-cloud representation with direct generation of MANO hand parameters and rigid object pose parameters. This variant is the weakest of the three, with the lowest CSIoU on every split and the highest IV on three of the four. It also has the lowest pass rates of our variants on all four criteria under both evaluators. These results suggest that directly generating low-dimensional structured motion is harder to optimize, while our explicit 4D geometry provides a more learnable and stable intermediate space for HOI generation.

\medskip\noindent\textbf{w/o canonical coordinates.}
In this variant, we remove the canonical coordinate channels and generate only per-frame 3D geometry. This setting is the closest to the full model in seven of the eight columns of \cref{tab:main_quant_taco} and on every criterion under the VLM judge, but it remains worse than the complete model in every column, and human raters are harsher on it: its NP and KP pass rates fall by about 14 points. This confirms that canonical coordinates provide a useful implicit tracking signal, making the generated 4D geometry more temporally aligned and easier to recover into stable HOI motion.

\section{Conclusion}
\label{sec:conclusion}
In this paper, we present HOI-World, which brings the priors of a pretrained video diffusion model to 4D hand-object forecasting. By extending the model with a point-cloud branch, it jointly synthesizes future RGB videos and aligned 4D geometry, from which MANO hands and rigid object poses are recovered. Extensive experiments show that HOI-World improves contact consistency and reduces interpenetration over prior HOI motion generators, follows text prompts more faithfully, and generalizes to in-the-wild images.

\medskip\noindent\textbf{Limitations.}
HOI-World recovers objects as rigid bodies, so articulated and deformable objects are out of scope. It generates 41 frames per sample, with geometry at every fourth frame, and nothing enforces physics: some interpenetration remains (\cref{tab:main_quant_taco}). Training is costly (\cref{sec:exp}). Finally, our comparison with prior motion generators is not like-for-like, as HOI-World also observes the first frame.

\clearpage   %
\pdfbookmark[1]{LLM Usage Statement}{llm}
\section*{LLM Usage Statement}
\label{sec:llm}
We used LLMs and other generative AI tools as follows.
\emph{Research.} Coding assistants, including Claude Code and Codex, were used extensively in the code implementation and in the experiments, and a vision-language model (VLM) served as the automatic judge in the pass-rate study (\cref{tab:user_study}).
\emph{Writing.} Claude Code was also used extensively in preparing this manuscript from an earlier draft by the authors. It edited the text throughout, including reorganizing the introduction and related work, rewriting figure and table captions, condensing the method section, unifying the notation, and checking the wording of the experimental claims against the tables; searched for related work and checked every bibliographic entry against its source; and wrote the scripts that crop, re-stack, relabel, and downsample our figures, without generating or altering any image content.
The authors designed the method and the experiments, reviewed all code, results, and text, and take full responsibility for the content.

{
    \small
    \pdfbookmark[1]{References}{refs}

}

\clearpage

\twocolumn[\centering\Large\bfseries Supplementary Material\par\vspace{1em}]
\appendix

\section{Details of Recovering Parameterized Hand-Object Motion}
\label{sec:supp_recover}

This section provides the full post-processing procedure used to recover parameterized hand-object motion from the generated canonicalized 4D point-cloud sequence. Each decoded point carries its current 3D position, canonical coordinates anchored to the first frame, and an instance-aware marker code that separates hand and object regions. We recover rigid object motion and MANO hand parameters~\cite{romero2022mano} with two separate pipelines.

\subsection{Object Pose Recovery}
\label{subsec:supp_object_recover}

The object branch models rigid motion over time. For each decoded object point, the canonical coordinate triplet indicates its anchored position in the first frame, while the current coordinate gives its location in the target frame. Although these correspondences may contain noise, they provide a strong initialization for rigid fitting.

We adopt a coarse-to-fine pipeline. First, we estimate an initial rigid transform from the canonical-to-current point pairs via correspondence-based alignment. We then refine this initialization with a correspondence-free geometric registration step (point-to-plane ICP~\cite{besl1992icp}) between the transformed canonical object geometry and the decoded target-frame points. Temporal smoothing across neighboring frames is applied to further stabilize the trajectory.

\subsection{Hand Parameter Recovery with Canonical Proxy Anchors}
\label{subsec:supp_hand_recover}

The hand branch is more challenging: the hand is articulated, and the decoded points are produced by querying an implicit field on a volumetric grid. These grid-sampled points do not lie exactly on the MANO surface, so direct point-wise matching between decoded positions and mesh vertices is unreliable. We instead introduce a \emph{canonical proxy anchor} mechanism that converts the grid-sampled geometry into stable, differentiable surface queries on the parametric MANO model.

Let $\mathcal{M}_0 = (\mathbf{V}_0,\,\mathcal{F})$ be the canonical MANO mesh from the initial-frame parameters, where $\mathbf{V}_0 \in \mathbb{R}^{V \times 3}$ are vertex positions and $\mathcal{F}$ is the triangle list. For a target frame~$t$, let $\{(\mathbf{x}_t^{(i)},\, \mathbf{c}^{(i)})\}_{i=1}^{K}$ be the $K$ decoded hand points, with $\mathbf{x}_t^{(i)} \in \mathbb{R}^3$ the current position and $\mathbf{c}^{(i)} \in \mathbb{R}^3$ the canonical coordinate.

\noindent\textbf{Step 1: Anchor binding.}
We project each canonical coordinate $\mathbf{c}^{(i)}$ onto the canonical mesh $\mathcal{M}_0$ by finding the nearest triangle:
\begin{equation}
f_i = \arg\min_{f \in \mathcal{F}} \; \mathrm{dist}\!\bigl(\mathbf{c}^{(i)},\; \triangle(\mathbf{V}_0[f])\bigr),
\end{equation}
and computing the barycentric coordinates $\boldsymbol{\lambda}_i = (\lambda_i^{0}, \lambda_i^{1}, \lambda_i^{2})$ of the closest point on triangle $f_i$, so that
\begin{equation}
\mathbf{c}^{(i)} \approx \lambda_i^{0} \, \mathbf{V}_0[f_i^{0}] + \lambda_i^{1} \, \mathbf{V}_0[f_i^{1}] + \lambda_i^{2} \, \mathbf{V}_0[f_i^{2}],
\label{eq:anchor_bind}
\end{equation}
where $f_i^{0}, f_i^{1}, f_i^{2}$ are the vertex indices of face $f_i$. The resulting binding set $\mathcal{B} = \{(f_i,\, \boldsymbol{\lambda}_i)\}_{i=1}^{K}$ is computed once and held fixed throughout optimization.

\noindent\textbf{Step 2: Differentiable surface query.}
Let $\Theta = (\mathbf{r},\, \boldsymbol{\theta},\, \mathbf{t})$ denote the MANO parameters to optimize, where $\mathbf{r} \in \mathbb{R}^3$ is the global orientation (axis-angle), $\boldsymbol{\theta} \in \mathbb{R}^{45}$ the articulation pose, and $\mathbf{t} \in \mathbb{R}^3$ the translation. A forward pass through MANO yields posed vertices $\mathbf{V}(\Theta) \in \mathbb{R}^{V \times 3}$. The corresponding surface point for each anchor is
\begin{equation}
\mathbf{s}_i(\Theta) = \lambda_i^{0} \, \mathbf{V}(\Theta)[f_i^{0}] \,+\, \lambda_i^{1} \, \mathbf{V}(\Theta)[f_i^{1}] \,+\, \lambda_i^{2} \, \mathbf{V}(\Theta)[f_i^{2}].
\label{eq:surface_query}
\end{equation}
Since the bindings $(f_i,\, \boldsymbol{\lambda}_i)$ are constants, $\mathbf{s}_i(\Theta)$ is a linear function of the vertex positions and therefore differentiable with respect to $\Theta$ through the MANO forward kinematics chain.

\noindent\textbf{Step 3: Fitting.}
We minimize
\begin{equation}
\mathcal{L}(\Theta) = \frac{1}{K}\sum_{i=1}^{K} \|\mathbf{s}_i(\Theta) - \mathbf{x}_t^{(i)}\|^2 \;+\; \lambda_{\mathrm{reg}} \, \|\boldsymbol{\theta}\|^2,
\label{eq:hand_fitting}
\end{equation}
where the first term aligns the posed surface queries to the decoded current-frame positions, and the second is a light pose prior that prevents degenerate articulations. We keep $\lambda_{\mathrm{reg}}$ small so that the geometric term dominates. The optimization is performed with Adam and typically converges within a few hundred steps.

\begin{figure*}[t]
\centering{\includegraphics[width=\linewidth]{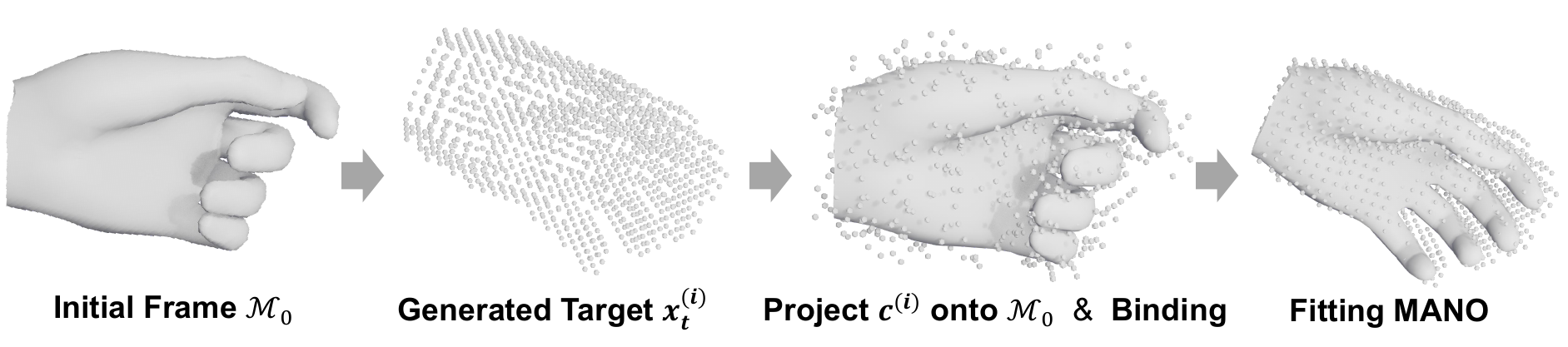}}
\caption{Recovering MANO parameters with canonical proxy anchors. From left to right: the initial-frame MANO mesh $\mathcal{M}_0$; the generated grid-sampled hand points of a target frame; their canonical coordinates projected onto $\mathcal{M}_0$, which fixes one surface binding per point; and the MANO mesh fitted to the target points through these bindings.
}
\label{fig:supp_fig}
\end{figure*}

\subsection{Analysis}
\label{subsec:supp_recover_discussion}

We illustrate the full hand parameter recovery pipeline in Fig.~\ref{fig:supp_fig}. Starting from the initial-frame MANO mesh $\mathcal{M}_0$ (leftmost), the model generates a target-frame grid-sampled point cloud $\{\mathbf{x}_t^{(i)}\}$ that captures the hand geometry at a new articulation state (second panel). Each decoded point also carries a canonical coordinate $\mathbf{c}^{(i)}$, which is projected onto $\mathcal{M}_0$ to establish fixed barycentric bindings (third panel). As shown, the projected canonical points float around the mesh surface due to grid quantization noise and generation artifacts, yet they remain close enough to provide reliable per-point surface correspondences. With these fixed anchor bindings, the MANO parameters $\Theta$ are optimized via Eq.~\eqref{eq:hand_fitting}, yielding a fitted mesh that closely matches the decoded target-frame geometry (rightmost panel). In practice, the optimization converges within a few hundred Adam steps and recovers hand parameters that are geometrically faithful to the generated point cloud, as evidenced by the close alignment between the fitted mesh and the target points in the rightmost panel of Fig.~\ref{fig:supp_fig}.

\section{Implementation Details}
Our implementation follows the common practice of recent latent 3D generation and video fine-tuning works: we keep the pretrained VAEs fixed and only adapt the generative backbone to the new multimodal latent space. Specifically, the RGB branch is initialized from a pretrained Wan2.2~\cite{wan2025wan} video latent diffusion model, including its video VAE, text encoder, and DiT backbone. The geometry branch is built from a pretrained point-cloud VAE~\cite{li2024craftsman3d} in the spirit of 3DShape2VecSet-style~\cite{zhang20233dshape2vecset} latent set autoencoders, and is trained beforehand on canonicalized HOI point clouds. In our default setting, each training sample contains $T{=}41$ frames. For each frame, we sample $N{=}8{,}192$ points from the union of hand and object surfaces, and each point contains 9 channels: dynamic 3D coordinates, canonical coordinates inherited from the first frame, and a 3-channel instance-aware marker code. The point-cloud VAE encodes each frame into $M{=}1024$ latent tokens of dimension $d{=}64$. During decoding, we use a two-stage query strategy: a coarse grid of resolution $64^3$ is first used to identify active regions, followed by $4^3$ resolution local queries in each occupied cell to recover the final canonicalized 4D point cloud. The geometry VAE is trained with a reconstruction loss over occupancy, canonical coordinates, and marker channels, together with a standard KL regularization term. In practice, we weight the occupancy, canonical-coordinate, marker, and KL terms by $(1.0, 5.0, 1.0, 10^{-4})$, respectively. These values are chosen to emphasize geometric correspondence recovery while keeping the latent space stable; they can be adjusted without changing the overall framework.

For joint generation, we concatenate the video latent tokens and the geometry latent tokens along the token dimension and feed them into the Wan2.2 DiT for unified denoising. We adopt a flow-matching objective on the concatenated latent representation, while conditioning on the text prompt, the first RGB frame, and the first-frame geometry latent. During training, we use AdamW with learning rate $1\times 10^{-5}$, weight decay $0.01$, and cosine decay with a short warmup. To preserve the strong visual prior of the pretrained video model, we freeze the video VAE and text encoder, and fine-tune the DiT together with lightweight geometry projection layers that map geometry latents into the video latent space. We also apply classifier-free guidance on the text condition and randomly drop the first-frame RGB or geometry condition with small probability during training to improve robustness at test time. At inference, we sample with 50 denoising steps, and the guidance scale is 3.5. The generated geometry sequence is then decoded by the point-cloud VAE and converted into parameterized hand-object motion through the recovery procedure described in the main paper and Sec.~\ref{subsec:supp_hand_recover}.

\section{More Results}\label{sec:more}
\begin{figure*}[p]
\centering{\includegraphics[width=\linewidth,height=0.9\textheight,keepaspectratio]{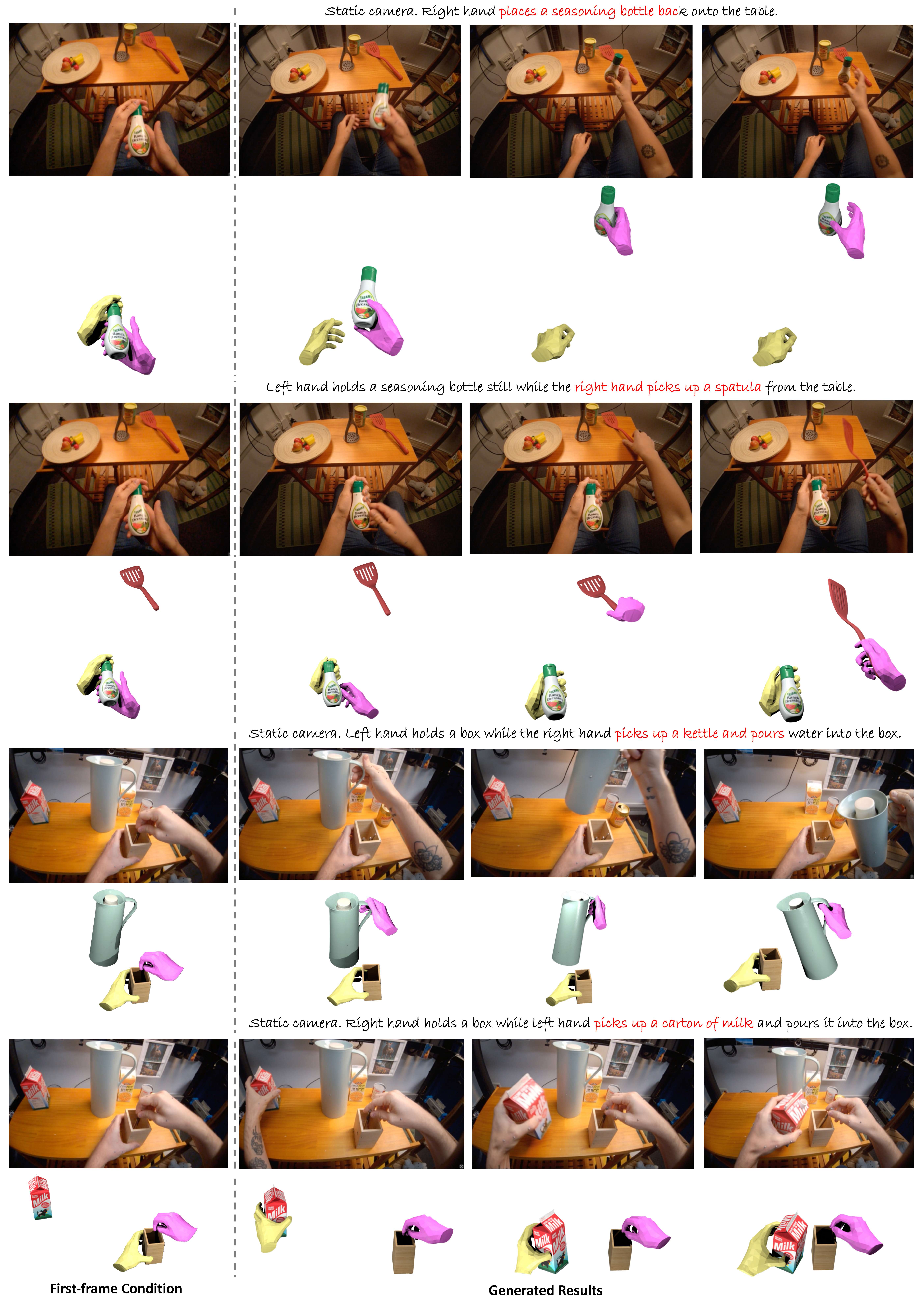}}
\caption{Different futures from the same first frame, at full size and for two scenes (the lower one is the scene of the corresponding figure in the main paper). Each pair of examples starts from the same first-frame condition (left of the dashed line) and differs only in the text prompt (key phrase in red). For each example, the generated video is shown above the recovered hands and objects.
}
\label{fig:more}
\end{figure*}

\begin{figure*}[p]
\centering{\includegraphics[width=\linewidth]{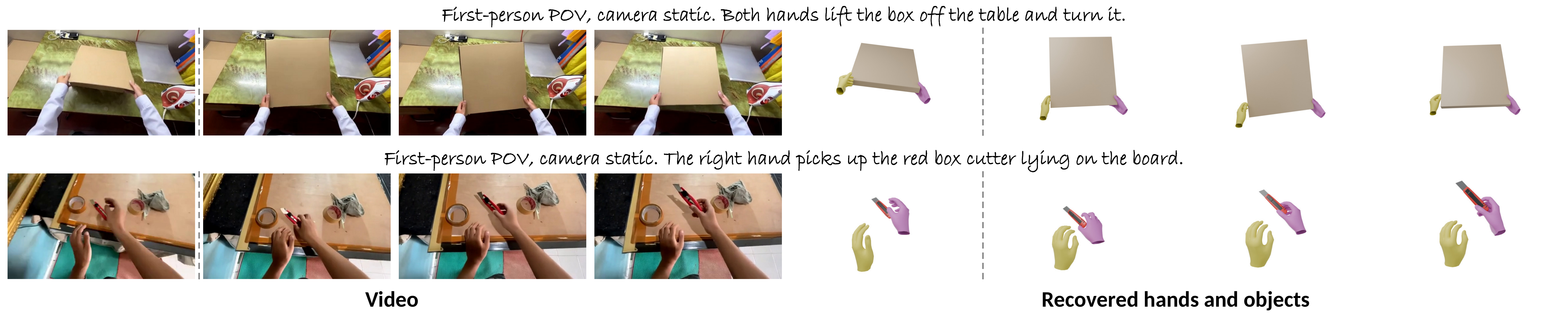}}
\caption{Additional in-the-wild results, in the same layout as the in-the-wild figure of the main paper.
}
\label{fig:wild_more}
\end{figure*}

\begin{figure*}[p]
\centering{\includegraphics[width=\linewidth]{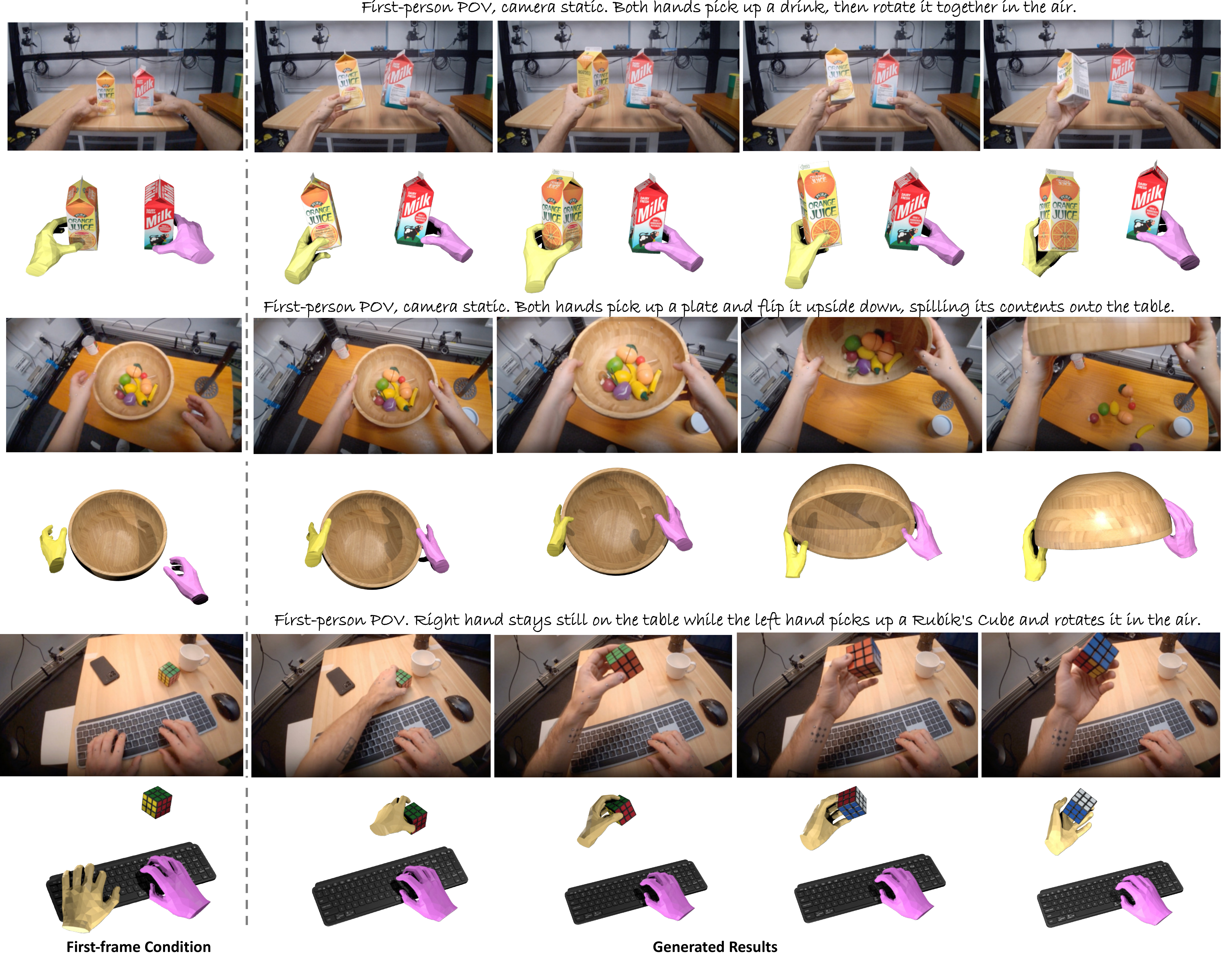}}
\caption{Results on HOT3D. Left of the dashed line is the first-frame condition, right of it are four generated frames. For each prompt, the top row shows the generated video and the bottom row the hands and objects recovered from the generated 4D point clouds, which follow the video frame by frame. Recovered object poses are applied to the dataset's object models for display.
}
\label{fig:results_hot3d}
\end{figure*}

\begin{figure*}[p]
\centering{\includegraphics[width=\linewidth]{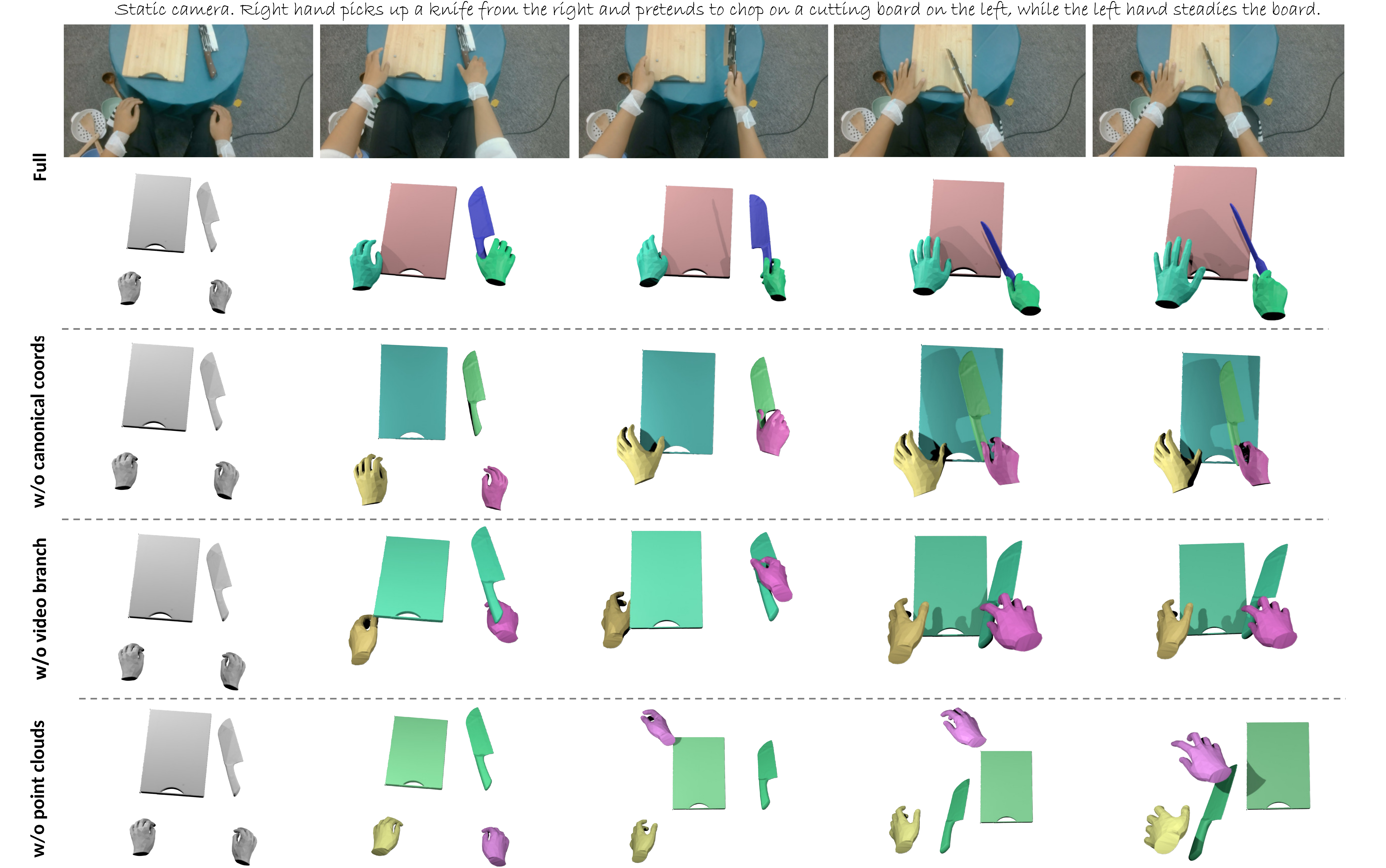}}
\caption{Qualitative ablation on one test prompt. The top row is the video generated by the full model; each following row shows the hands and objects recovered from one variant, starting from the same first-frame condition (gray, left). The variants show misplaced hands, interpenetration, or drifting objects.
}
\label{fig:ab}
\end{figure*}

\begin{figure*}[p]
\centering{\includegraphics[width=\linewidth]{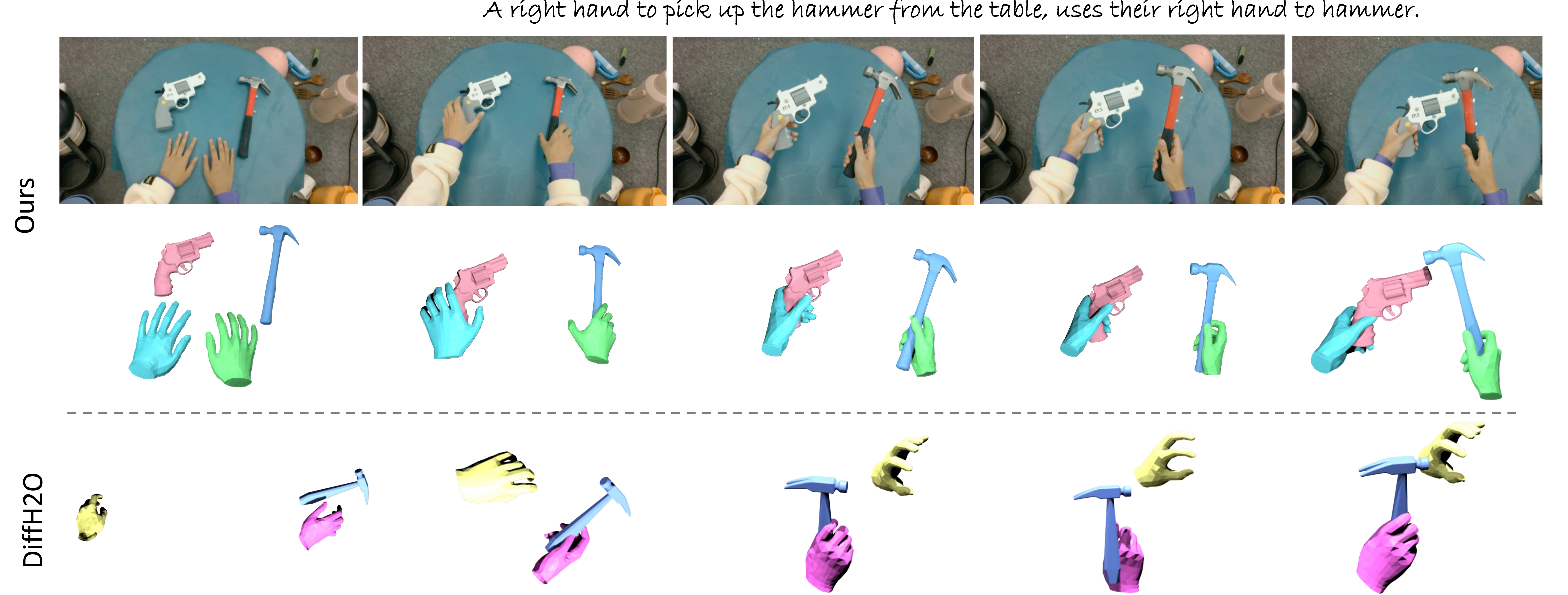}}
\caption{Additional comparison with DiffH2O, in the same layout as the comparison figure of the main paper.
}
\label{fig:comp_more}
\end{figure*}

\cref{fig:more,fig:wild_more,fig:results_hot3d,fig:comp_more} present additional results, and \cref{fig:ab} compares the three ablated variants with the full model on one prompt. At the top of \cref{fig:more}, we show that given the same initial frame—two hands holding a bottle—the model can generate multiple plausible future states, including both subsequent videos and corresponding hand-object interactions. These include i) placing the bottle back onto the table, and ii) continuing to hold the bottle while picking up a spatula. Similarly, the bottom part of \cref{fig:more} illustrates that the model is capable of dreaming diverse future scenarios, such as picking up a kettle to pour water or picking up a carton of milk. These results demonstrate the model's flexibility and generalization ability in generating hand-object interactions.

\clearpage
\section{Semantic-and-Physical Pass-Rate Study}\label{sec:study}

Automatic geometry metrics such as CSIoU and IV capture only part of the quality of generated HOI dynamics. We therefore complement them with a semantic-and-physical pass-rate study that evaluates whether a generated sample is not only geometrically reasonable, but also semantically aligned with the intended interaction and visually consistent across modalities. Concretely, each test case consists of a text prompt, an initial RGB frame, and the corresponding first-frame canonicalized point cloud.
We curate a benchmark set of 100 prompts covering diverse hand-object interactions, including rigid-object manipulation, bimanual coordination, and fine-grained contact changes.
For each prompt, every method generates one motion sequence.
We render the resulting 4D geometry into videos using the recovered MANO hand meshes and object transforms, and present the outputs to both a VLM-based judge and human raters. Following the protocol in the main paper, each sample is evaluated with four binary criteria: \textbf{NP} (no obvious interpenetration), \textbf{KP} (kinematic plausibility), \textbf{SC} (semantic consistency with the prompt and conditioning frame), and \textbf{VGC} (video-geometry consistency). The fourth criterion is only applicable to methods that explicitly generate both modalities. For all criteria, evaluators answer only \textit{pass} or \textit{fail}, and we report the average pass rate over all judged samples.

For the VLM-based evaluation, we adopt a criterion-specific prompting protocol to reduce ambiguity and minimize criterion leakage. Rather than using a single generic question, we query the judge separately for each criterion with a fixed instruction format that includes: (i) the rendered video, (ii) the text prompt and conditioning first frame when semantic alignment must be assessed, (iii) a precise definition of the target criterion, and (iv) the required output format. The judge is explicitly instructed to rely only on visible evidence in the provided sample and to avoid inferring hidden correctness beyond what can be observed. To improve consistency, we further specify what should be ignored (e.g., minor rendering noise that does not affect the target criterion) and what constitutes a failure. As one example, for \textbf{NP} (no obvious interpenetration), we use the following prompt:
\begin{quote}
\small
You are an expert evaluator for generated hand-object interaction videos.

Your task is to judge only this criterion: \textbf{No obvious interpenetration (NP)}.

A video should \textbf{PASS} if there is no clearly visible unrealistic geometric intersection between the hand and the object, or within the hand itself. A video should \textbf{FAIL} if there is obvious penetration, such as fingers passing through solid object parts, the palm sinking into the object, or severe impossible overlap of hand/object geometry.

Instructions:
\begin{itemize}
    \item Judge \textbf{only} visible geometric intersection, not semantic consistency with the prompt and conditioning frame, that is another task.
    \item Ignore semantic correctness, action intent, and text alignment.
    \item Ignore minor rendering noise or shading artifacts that do not indicate true penetration.
    \item If there is clear visible penetration at any meaningful moment, output FAIL.
    \item If no clear penetration is visible, output PASS.
\end{itemize}

Output exactly in the following json format:

\{

"Decision": \textless"PASS" or "FAIL"\textgreater,

"Reason": \textless{}one concise sentence based only on visible evidence\textgreater

\}
\end{quote}
We use analogous prompts for the other criteria by replacing the criterion definition and the task-specific context while keeping the decision policy and output format unchanged. To reduce stochastic variation, each query is repeated three times with slight order randomization, and the final judgment is determined by majority vote.

For human evaluation, we recruit 14 raters with mixed technical backgrounds and provide them with a one-page instruction sheet containing positive and negative examples for each criterion. The raters evaluate 140 cases, and each case is rated by at least three raters. We use majority vote to obtain the final human decision per case and criterion. To avoid presentation bias, method names are anonymized and the sample order is randomized independently for each evaluator. This study is intended to measure aspects not fully captured by automatic metrics, and also to provide diagnostic signals for future improvements. In particular, failures under NP and KP usually indicate issues in contact modeling or motion smoothness, while failures under SC and VGC more often reveal weak semantic control or inconsistency between generated appearance and geometry.

\end{document}